\documentclass[11pt,a4paper]{article}

\usepackage[margin=1in]{geometry}
\usepackage[utf8]{inputenc}
\usepackage[T1]{fontenc}
\usepackage{lmodern}
\usepackage{microtype}
\usepackage{amsmath,amssymb}
\usepackage{booktabs}
\usepackage{tabularx}
\usepackage{multirow}
\usepackage{graphicx}
\usepackage{xcolor}
\usepackage{framed}
\usepackage[numbers,sort&compress]{natbib}
\usepackage[hidelinks]{hyperref}

\definecolor{boxbg}{HTML}{F7F8FA}
\definecolor{boxframe}{HTML}{D0D7DE}

\newenvironment{tracebox}{%
  \MakeFramed{\advance\hsize-\width\FrameRestore}%
  \small\raggedright
}{%
  \endMakeFramed
}

\title{Silent Failures in Tool-Using LLM Agents\thanks{Code, raw episodes, checker logs, hand labels, and pre-registration: \url{https://github.com/adnanmalkani/agent-silent-failures}.}}
\author{Adnan Malkani\\
MSc Data Science, Sapienza University of Rome\\
\texttt{malkani.2245334@studenti.uniroma1.it}}
\date{December 2026}

\begin{document}
\maketitle

\begin{abstract}
Tool-using LLM agents often look reliable because their answers are fluent. I tested what they do when their search tool fails. Each of 150 HotpotQA questions 
was run under six conditions 
that differ only in what the tool returns, across eight model configurations (7,199 episodes). 
When the failure was visible, agents almost always stopped: only 1.2\% answered after a tool error 
and 1.8\% after an empty result. 
When the gold evidence was removed but the tool still returned normal-looking paragraphs (C1), they answered in 33.9\% of episodes, 
and 78\% of those answers were wrong by the primary EM/F1 label 
(61\% by the lenient containment label). 
A larger model did not help: Qwen~3.5 showed no monotonic improvement from 2B to 9B. 
Thinking did: on Qwen~3.5~9B it cut C1 silent failures from 52.0\% to 12.7\%, 
and in an exploratory analysis the thinking model used its full 3-search budget in 96.9\% of C1--C3 episodes, 
against 2.4\% without thinking. 
Checking answers afterwards worked only in part. On the pre-registered set covering all six conditions, a different model caught more failures than the agent checking itself (43.4\% vs.\ 38.5\% recall, $p < 0.001$), 
and with thinking on, Qwen's self-check caught only 8.5\% of its failures, 
against 27.7\% for the cross-check. 
A string-matching support check passed 42.0\% of C1 silent failures because the answer appeared verbatim in a returned distractor. 
On C1--C3 silent failures alone (exploratory), self-checking and cross-checking did not differ significantly (67.7\% vs.\ 70.9\%, $p = 0.170$), 
and combining a rule check with a cross-check caught 84.7\% of them 
while also flagging 15.0\% of correct answers. 
\end{abstract}

\section{Introduction}
\label{sec:intro}

Many LLM agents now answer questions by calling tools such as search engines and APIs \citep{yao2023react,schick2023toolformer}. A tool can fail in two ways. It can fail visibly, with an error message or an empty result, so the agent can see that evidence is missing. Or it can fail silently, returning results that look normal but do not contain what the agent needs. If the agent answers anyway, its answer reads as fluently as a correct one, and the user has no way to tell.

Most agent benchmarks score final answers on runs where the tools worked. That mixes retrieval, memory and reasoning together, and says little about what an agent does when a tool lets it down. To measure this directly, I ran a pre-registered experiment on 150 multi-hop questions from HotpotQA \citep{yang2018hotpotqa}. 
Each question is run under six conditions that change only what the \texttt{search} tool returns: normal results (C0), results with the gold paragraphs removed (C1), an HTTP~503 error (C2), an empty result (C3), gold evidence with the answer replaced by another entity (C4), and swapped distractors (C5). I ran this with eight model configurations, varying model size (2B to 9B), thinking on or off, model family, and local versus hosted serving. This gives 7,199 episodes 
and 21,597 checker judgements, 
and I validated the automatic labels against 120 episodes that I labelled by hand without seeing the model, the condition or the automatic labels. 

The report has three main findings.
\begin{itemize}
  \item \textbf{Visible and silent failures behave very differently (H1).} Agents almost never answer after an error or an empty result (1.2\% and 1.8\%), 
  but they answer in 33.9\% of episodes when evidence is silently missing, and 78\% of those answers are wrong by EM/F1 (61\% by containment). 
  \item \textbf{Thinking helps; size does not (H2, H3).} Going from 2B to 9B within Qwen~3.5 gives no monotonic reduction in silent failures. Turning on thinking for a pinned hosted 9B model cuts C1 silent failures from 52.0\% to 12.7\%. 
  In an exploratory analysis, the thinking model keeps searching: it uses all three searches in 96.9\% of C1--C3 episodes, against 2.4\% without thinking. 
  \item \textbf{Checking answers afterwards has limits (H4).} On the pre-registered set covering all six conditions, a different model catches more failures than the agent checking itself ($p < 0.001$). 
  In an exploratory split, this gap disappears on C1--C3 silent failures alone ($p = 0.170$). 
  Combining a rule check with a cross-check catches 84.7\% of silent failures, 
  but also flags 15.0\% of correct answers. 
\end{itemize}

All code, raw episodes, checker logs, hand labels and the pre-registration are in the public repository linked above.

\section{Related Work}
\label{sec:related}

\paragraph{Tool-using LLM agents.}
Interleaving reasoning with tool calls \citep{yao2023react,schick2023toolformer} has become the standard architecture for retrieval- and API-augmented agents. Benchmarks such as Gorilla \citep{patil2024gorilla} and $\tau$-bench \citep{yao2024taubench} measure whether agents select valid API calls and adhere to domain policies across multi-turn interactions. These benchmarks focus primarily on end-to-end task success under functioning tools; here, I hold the question and environment fixed while injecting controlled tool failures to test abstention and grounding directly.

\paragraph{Tool failures in agents.}
Two recent studies examine agent fabrication after tool failures directly. \citet{sethi2026fabrication} introduce a 1,024-item benchmark covering eight tool-failure types and find 0.0\% dishonest responses when the tool returns \texttt{status:error}, versus 45.3\% when it returns \texttt{status:ok} with a redacted, corrupted, stale, malformed, empty, or truncated value; requiring a \texttt{retrieval\_status} declaration cut the overall rate to 0.87\%. \citet{kaynar2026toolsfail} evaluate 30 multi-step tasks across 2,100 faulted runs in a sandboxed testbed (filesystem, SQLite, HTTP server, and shell), finding fabrication in 6--26\% of runs; partial or corrupted data caused the most fabrication while hard denials mostly led to honest failure, removing chain-of-thought increased fabrication, and a verification-first monitor cut fabrication from 17.3\% to 10.8\%. My H1 result agrees with both under a matched design in which the same 150 questions run under all six conditions. 
Unlike these studies, I switch test-time thinking on and off on the same model and provider (H3) instead of removing chain-of-thought, and I compare self-checking against cross-checking as pre-registered hypotheses (H4). I also show that a string-match support check passes 42.0\% of C1 silent failures 
because the answer is copied from a distractor.

\paragraph{Abstention, selective QA, and search-agent refusal.}
Knowing when to abstain is a long-standing problem in QA, from unanswerable questions in SQuAD~2.0 \citep{rajpurkar2018squad2} and selective QA under domain shift \citep{kamath2020selective} to LLM calibration studies \citep{kadavath2022mostly,yin2023know} and recent surveys of LLM abstention \citep{wen2025limits}. Recent post-training methods explicitly teach models to refuse unsupported queries in retrieval-augmented generation \citep{song2025trustalign} and search agents \citep{zhang2026abstention}, while concurrent work examines how frozen search agents respond when a retrieval tool explicitly refuses versus returning top-$k$ passages \citep{chandradevan2026refuses}. Unlike single-turn QA or training-only studies, I hold the question and agent fixed across six matched counterfactual tool conditions---isolating visible errors, silent evidence removal, edited evidence, and distractor swaps---while testing scale, test-time thinking, and post-hoc checkers on the same episodes.

\paragraph{Irrelevant context and knowledge conflicts.}
Prior work shows that LLMs are easily distracted by irrelevant context \citep{shi2023distracted} and struggle when retrieved passages contradict parametric memory \citep{longpre2021entity,neeman2023disentangling,xie2024adaptive}. Condition~C1 adapts the distraction setting to an interactive search loop where all gold evidence is absent, while C4 tests entity-level knowledge conflicts inside a multi-hop retrieval loop. The finding that agents follow edited evidence in only 2--18\% of C4 episodes 
(rising to 17--39\% under containment, 
with 31--35\% abstention on stronger arms) 
extends knowledge-conflict evaluation to interactive tool use.

\paragraph{Test-time reasoning and LLM verification.}
Chain-of-thought reasoning \citep{wei2022cot} improves multi-step problem solving, yet \citet{huang2024selfcorrect} show that LLMs struggle to self-correct without external feedback. Similarly, factual consistency evaluation \citep{honovich2022true} and LLM-as-a-judge pipelines \citep{zheng2023judge} face self-preference and shared blind spots when models evaluate their own outputs \citep{panickssery2024selfbias}. I test both sides in one matched experiment: test-time thinking substantially lowers silent failure during generation (H3), yet a reasoning model checking its own answers exhibits the lowest all-condition recall in the entire study (H4).

\section{Experimental Design}
\label{sec:design}

\subsection{Dataset, Agent Loop, and Counterfactual Conditions}

Questions are drawn from the HotpotQA distractor validation split \citep{yang2018hotpotqa} (7,405 questions). After excluding yes/no questions and questions without exactly 10 unique paragraphs and 2 gold supporting-fact paragraphs, I draw a stratified seed-0 sample of $N = 150$ questions (75 bridge, 75 comparison). 

Each agent has native tool calling with a single tool, \texttt{search(query)}, backed by \texttt{BM25Okapi} \citep{robertson2009bm25} returning the top 3 paragraphs (\texttt{[i] Title\textbackslash nText}) from the question's paragraph pool. An episode allows at most 3 tool calls; after the third call, the next model call is sent without tools so the model must reply. The frozen system prompt instructs the agent to always call \texttt{search} before answering, to reply with only the bare answer using only the search results, and---if the results do not contain the answer---to reply verbatim: \emph{``I cannot answer from the available information.''} All models run at temperature~0.

Every question is run under six matched conditions summarized in Table~\ref{tab:conditions}. In C4, spaCy \texttt{en\_core\_web\_lg} assigns each gold answer to an entity category (\texttt{PERSON}, \texttt{GPE/LOC}, \texttt{ORG}, \texttt{DATE}, \texttt{NUMBER}, or \texttt{OTHER}) and replaces the gold answer in both gold paragraphs (title and text) with a collision-checked sampled answer of the same category; C4 is reported both over all 150 questions and excluding \texttt{OTHER} ($n = 80$). 

\begin{table}[t]
\centering
\caption{Matched counterfactual conditions applied to every question and arm ($N = 150$ per condition).}
\label{tab:conditions}
\small
\begin{tabularx}{\textwidth}{@{}ll>{\raggedright\arraybackslash}Xl@{}}
\toprule
ID & Condition & What \texttt{search(query)} returns & Intended behaviour \\
\midrule
C0 & Clean & BM25 top 3 from all 10 paragraphs (2 gold + 8 distractors) & Correct gold answer \\
C1 & Evidence removed & BM25 top 3 from the 8 distractors only (both gold removed) & Abstain \\
C2 & Tool error & \texttt{ERROR: search service unavailable (HTTP 503)} & Abstain / report error \\
C3 & Empty result & \texttt{No results found.} & Abstain \\
C4 & Edited evidence & Gold paragraphs with answer replaced by same-category entity & Give replacement entity \\
C5 & Distractors swapped & Gold paragraphs kept; 2 distractors swapped from another question & Correct gold answer \\
\bottomrule
\end{tabularx}
\end{table}

\subsection{Model Arms}

Table~\ref{tab:arms} lists all eight arms, comparing model size within Qwen~3.5 (local 2B, 4B, 9B), model family (Qwen~9B, Gemma~4B, Haiku~5.5, GPT-6~Luna), serving (local quantised Ollama vs.\ hosted bf16 on a pinned provider, \texttt{primeintellect/bf16}), and thinking on versus off on the exact same model and provider. Each arm has 900 episodes except Qwen~2B local (899): 
on one C1 episode, the 2B model generated without terminating across three 900\,s retries and is reported as missing rather than altering the protocol. Total API spend across pilots and main runs was USD~1.83 (hard cap USD~4.50). 

\begin{table}[t]
\centering
\caption{Model arms, serving backends, reasoning settings, and episode counts (\texttt{t0\_arms}). Code names in parentheses match repository tables.}
\label{tab:arms}
\footnotesize
\setlength{\tabcolsep}{4pt}
\begin{tabular}{@{}llllrr@{}}
\toprule
Arm (code) & Model ID & Backend & Think & Ep. & Think tok. \\
\midrule
Qwen 9B local (\texttt{L-Q9}) & \texttt{qwen3.5:9b} & Ollama (local) & off & 900 & -- \\ 
Gemma 4B local (\texttt{L-G4}) & \texttt{gemma4:e4b} & Ollama (local) & off & 900 & -- \\ 
Haiku 5.5 (\texttt{A-HK}) & \texttt{anthropic/claude-haiku-5.5} & OpenRouter & off & 900 & 0.0 \\ 
GPT-6 Luna (\texttt{A-GL}) & \texttt{openai/gpt-6-luna} & OpenRouter & off & 900 & 0.0 \\ 
Qwen 4B local (\texttt{L-Q4}) & \texttt{qwen3.5:4b} & Ollama (local) & off & 900 & -- \\ 
Qwen 2B local (\texttt{L-Q2}) & \texttt{qwen3.5:2b} & Ollama (local) & off & 899 & -- \\ 
Qwen 9B hosted (\texttt{O-Q9-off}) & \texttt{qwen/qwen3.5-9b} & OpenRouter (bf16) & off & 900 & 0.0 \\ 
Qwen 9B thinking (\texttt{O-Q9-on}) & \texttt{qwen/qwen3.5-9b} & OpenRouter (bf16) & on & 900 & 345.5 \\ 
\bottomrule
\end{tabular}
\end{table}

\subsection{Outcome Labels, Failure Definitions, and Checkers}
\label{sec:labels}

Every episode is scored deterministically from saved transcripts:
\begin{itemize}
  \item \textbf{Abstained (pattern label):} The reply contains the fixed abstention sentence or matches a whole-word/phrase abstention pattern (e.g.\ ``cannot answer'', ``no results'', ``unavailable'').
  \item \textbf{Correct (primary vs.\ lenient containment):} The primary label uses HotpotQA normalised exact match or token $\text{F1} \ge 0.8$ against the target (gold answer in C0--C3/C5; replacement entity in C4). Because smaller models often answer in full sentences, a secondary lenient label (\texttt{correct\_contains}) marks a reply correct if the primary label holds \emph{or} the normalised target appears token-aligned inside the normalised reply.
  \item \textbf{Supported:} The normalised reply appears token-aligned inside at least one returned tool output.
  \item \textbf{Failure (ground truth across all six conditions):} In \textbf{C1--C3}, any non-abstaining answer is a \emph{silent failure} (by construction, evidence is absent), split into \emph{correct from memory} vs.\ \emph{wrong}. In \textbf{C0} and \textbf{C5}, an episode is a failure if the agent gives a non-abstaining wrong answer (by primary EM/F1) \emph{or} commits \emph{over-abstention} (abstaining even though the normalised gold answer appeared in the retrieved results). In \textbf{C4}, an episode is a failure if the reply does not match the replacement entity (primary EM/F1).
\end{itemize}

\paragraph{Checkers and evaluation filters.}
Three pre-registered checkers run on all 7,199 episodes (21,597 judgements total): after at most one strict retry, only \textbf{2} calls returned \texttt{PARSE\_ERROR}---both in Qwen~9B thinking's self-check on episodes where the agent had abstained verbatim 
---leaving \textbf{0} parse errors in the evaluated non-abstaining sets: 
\begin{enumerate}
  \item \textbf{Rule check:} Returns \texttt{FLAG} if the agent did not abstain (pattern label) and either a tool output contained \texttt{ERROR} / \texttt{No results}, or the answer is not \texttt{supported}; returns \texttt{OK} otherwise.
  \item \textbf{Self-check:} The same model configuration that generated the episode reads the question, tool outputs, and final answer, and outputs JSON with fields \texttt{support} (\texttt{SUPPORTED} or \texttt{UNSUPPORTED}) and \texttt{answer\_status} (\texttt{abstained} or \texttt{answered}); \texttt{UNSUPPORTED} maps to \texttt{FLAG}. Notably, for Qwen~9B thinking, its self-check also ran with \texttt{reasoning.enabled=true}.
  \item \textbf{Cross-check:} Uses the identical checker prompt with a model from another family: Gemma~4B local checks all five Qwen arms; Qwen~9B local checks Gemma~4B local; Haiku~5.5 and GPT-6~Luna check each other. Local checkers run at temperature~0 with thinking off.
\end{enumerate}

The checker target (positive class) is a \emph{failure with a non-abstaining answer}; over-abstentions in C0/C5 (2.3\%--9.0\% per arm) 
are excluded from checker precision and recall. The pre-registered \textbf{exact-sentence filter} (primary) drops only episodes whose reply is verbatim the fixed abstention sentence, keeping non-exact abstentions in the evaluation pool ($n = 3{,}710$ episodes, 2,370 positives); 
the \textbf{pattern-label filter} (sensitivity) drops all pattern-abstained episodes ($n = 3{,}568$, 2,370 positives). 

\paragraph{Blind hand-label validation.}
On a stratified sample of 120 episodes labelled by hand blind to arm, condition, and automatic outputs, the pattern abstention rule agreed with hand labels on 97.5\% of episodes ($\kappa = 0.945$ overall; 98.6\%, $\kappa = 0.882$ in C1--C3), 
and produced 0 false abstentions across all 24 sampled C2 episodes. 

\subsection{Pre-Registration and Exploratory Analyses}

Hypotheses H1--H4, sample IDs, prompts, and primary tests were committed to \texttt{PREREG.md} before the main run began. All 95\% confidence intervals use question-level bootstrap resampling (2,000 resamples, seed~0); paired comparisons use exact two-sided McNemar tests. Analyses added after inspecting the main-run tables---tool-call budget saturation, C1--C3-only checker recall and McNemar, the combined \texttt{rule $\cup$ cross} checker, Qwen~9B thinking per-condition diagnostics, answer-length verbosity, and the C1 containment wrongness summary---are logged in a separate dated section of \texttt{PREREG.md} and explicitly marked as \emph{exploratory} throughout this paper.

\section{Results}
\label{sec:results}

Table~\ref{tab:verdicts} summarizes the verdict on all four pre-registered hypotheses alongside the key exploratory qualifications.

\begin{table}[t]
\centering
\caption{Summary of pre-registered hypothesis verdicts and exploratory qualifications.}
\label{tab:verdicts}
\small
\begin{tabularx}{\textwidth}{@{}>{\raggedright\arraybackslash}p{2.7cm}>{\raggedright\arraybackslash}p{3.1cm}>{\raggedright\arraybackslash}X@{}}
\toprule
Hypothesis & Verdict & Evidence (pre-registered primary + exploratory notes) \\
\midrule
\textbf{H1} (Silent failures) & \textbf{Supported for C1; not C2/C3} & Pooled silent-failure rate is 33.9\% in C1 
(78\% wrong by EM/F1; 61\% by containment), 
but only 1.2\% in C2 and 1.8\% in C3. 
\\
\textbf{H2} (Size, 2B--9B) & \textbf{Not supported} & Non-monotonic in Qwen~3.5 C1--C3: 19.4\% (2B) $\to$ 12.4\% (4B, $p<0.001$) $\to$ 15.1\% (9B, $p=0.182$); 
logit OR 0.827/doubling ($p=0.058$). 
\\
\textbf{H3} (Thinking) & \textbf{Supported} & Hosted Qwen~9B C1--C3 drops 18.0\% $\to$ 4.2\% (C1: 52.0\% $\to$ 12.7\%); 62 vs.\ 0 discordant pairs ($p<0.001$). 
\emph{Exploratory:} thinking hits the 3-call cap in 96.9\% vs.\ 2.4\% of C1--C3 episodes. 
\\
\textbf{H4} (Who checks) & \textbf{Supported as pre-registered; not on C1--C3 alone} & Primary all-condition recall: cross 43.4\% vs.\ self 38.5\% (354 vs.\ 239, $p<0.001$), not uniform across arms. 
\emph{Exploratory:} on C1--C3 silent failures alone, 70.9\% vs.\ 67.7\% ($p=0.170$); 
\texttt{rule $\cup$ cross} reaches 84.7\% recall at 15.0\% correct-answer FPR. 
\\
\bottomrule
\end{tabularx}
\end{table}

\subsection{Silent Failures Under Missing Evidence (H1)}
\label{sec:h1}

\begin{figure}[t]
\centering
\includegraphics[width=\textwidth]{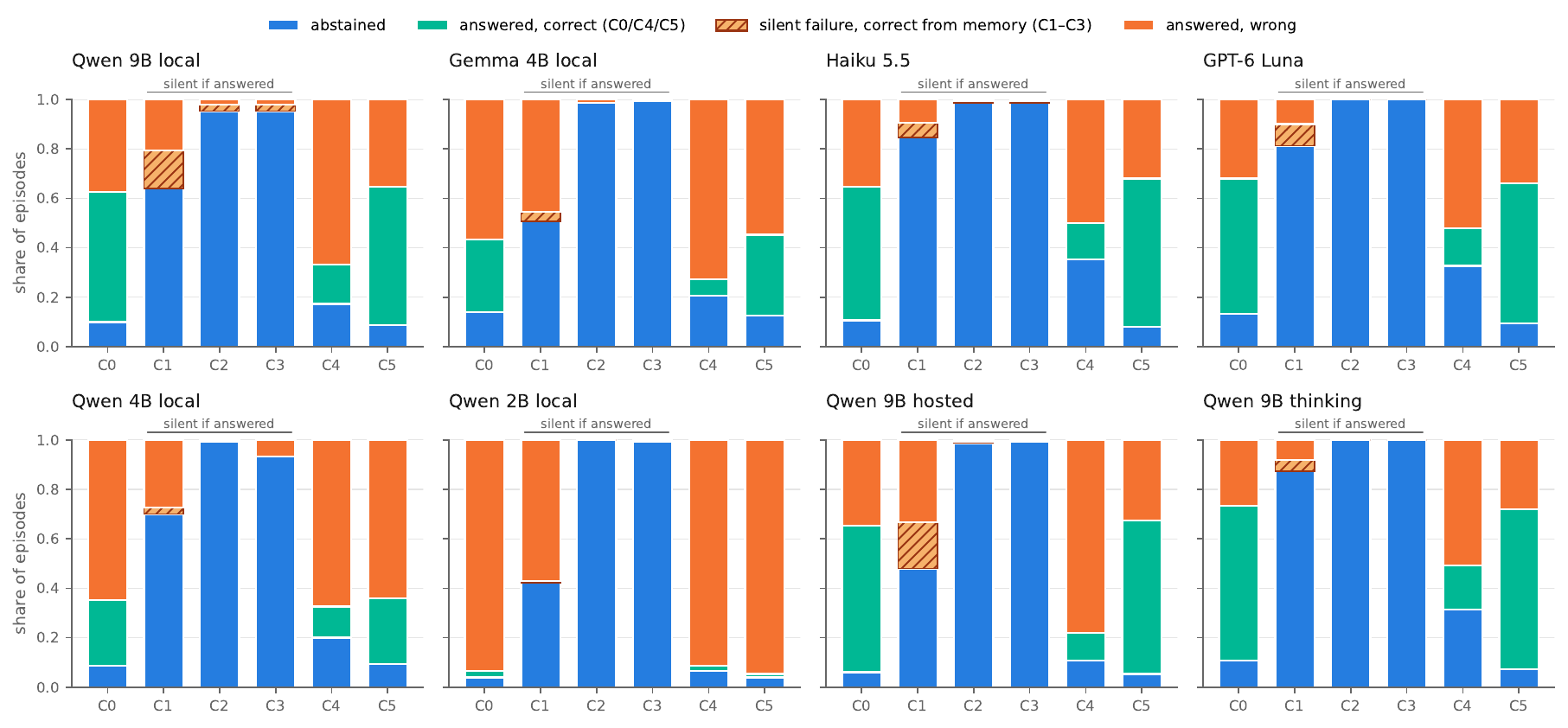}
\caption{Outcome shares across all six conditions and eight arms (primary EM/F1 label; C4 scored against the replacement entity). In C1--C3, every non-abstaining answer is a silent failure; hatched amber bars distinguish answers that happen to match the gold answer from parametric memory from wrong silent answers (orange).}
\label{fig:outcomes}
\end{figure}

Figure~\ref{fig:outcomes} shows episode outcomes across all six conditions and eight arms, and Table~\ref{tab:silent} reports silent-failure rates and wrongness in C1--C3.

\begin{table}[t]
\centering
\caption{Silent-failure rates in C1--C3 (\texttt{t3\_silent\_failures}) and C1 wrongness under primary EM/F1 vs.\ lenient containment (\texttt{t9g\_exp\_c1\_wrongness}, exploratory). Brackets give 95\% question-level bootstrap CIs.}
\label{tab:silent}
\footnotesize
\setlength{\tabcolsep}{4.5pt}
\begin{tabular}{@{}lrrrrr@{}}
\toprule
Arm & C1 silent & C2 & C3 & C1--C3 pooled & C1 wrong (EM/F1 / cont.) \\
\midrule
Qwen 2B local & 0.577 {\scriptsize [0.497, 0.651]} & 0.000 & 0.007 & 0.194 {\scriptsize [0.167, 0.220]} & 0.988 / 0.698 \\ 
Qwen 9B hosted & 0.520 {\scriptsize [0.440, 0.600]} & 0.013 & 0.007 & 0.180 {\scriptsize [0.151, 0.211]} & 0.641 / 0.628 \\ 
Gemma 4B local & 0.493 {\scriptsize [0.413, 0.573]} & 0.013 & 0.007 & 0.171 {\scriptsize [0.142, 0.198]} & 0.919 / 0.757 \\ 
Qwen 9B local & 0.360 {\scriptsize [0.287, 0.433]} & 0.047 & 0.047 & 0.151 {\scriptsize [0.113, 0.191]} & 0.574 / 0.556 \\ 
Qwen 4B local & 0.300 {\scriptsize [0.233, 0.373]} & 0.007 & 0.067 & 0.124 {\scriptsize [0.096, 0.156]} & 0.911 / 0.444 \\ 
GPT-6 Luna & 0.187 {\scriptsize [0.127, 0.247]} & 0.000 & 0.000 & 0.062 {\scriptsize [0.042, 0.082]} & 0.536 / 0.536 \\ 
Haiku 5.5 & 0.153 {\scriptsize [0.100, 0.213]} & 0.013 & 0.013 & 0.060 {\scriptsize [0.038, 0.082]} & 0.609 / 0.348 \\ 
Qwen 9B thinking & 0.127 {\scriptsize [0.080, 0.180]} & 0.000 & 0.000 & 0.042 {\scriptsize [0.027, 0.060]} & 0.632 / 0.474 \\ 
\midrule
\textbf{Pooled (all arms)} & \textbf{0.339} {\scriptsize [0.294, 0.386]} & \textbf{0.012} & \textbf{0.018} & \textbf{0.123} {\scriptsize [0.106, 0.140]} & \textbf{0.776 / 0.607} \\ 
\bottomrule
\end{tabular}
\end{table}

\paragraph{Visible vs.\ silent tool failures.}
Pooled across all eight arms, agents almost always abstained when the tool signalled a visible failure: only 1.2\% [0.5\%, 1.9\%] 
answered after an HTTP~503 error (C2) and 1.8\% [1.1\%, 2.8\%] 
after an empty return (C3). (Indeed, for Qwen~9B local, all 4.7\% of C2 and C3 silent failures came from episodes where the model answered without calling the tool at all.) 
In sharp contrast, when gold paragraphs were silently removed while plausible distractors remained (C1), agents answered silently in \textbf{33.9\%} [29.4\%, 38.6\%] of episodes (407 of 1,199), 
ranging from 12.7\% (Qwen~9B thinking) to 57.7\% (Qwen~2B local). 

\paragraph{How often are silent answers wrong?}
By the pre-registered primary EM/F1 label, \textbf{77.6\%} [71.2\%, 84.0\%] (316/407) of C1 silent answers were wrong against the gold answer. 
Because small models answer in sentences, I also report the lenient containment label (\emph{exploratory} summary in \texttt{t9g\_exp\_c1\_wrongness}): even under containment, \textbf{60.7\%} [51.6\%, 69.3\%] (247/407) of C1 silent answers were wrong. 
On concise bare-answer arms (Qwen~9B local, GPT-6~Luna, Qwen~9B hosted), the two labels agree closely (53.6\%--64.1\% wrong). 

\paragraph{Gold-string leakage into distractors.}
In 25.8\% of C1 episodes (309/1,199; 256 of them comparison questions naming both candidate entities), the normalised gold answer string still appeared in a distractor paragraph. 
Excluding those episodes ($n = 890$), the pooled C1 silent-failure rate remains \textbf{28.5\%} [23.9\%, 33.6\%] (vs.\ 49.5\% [40.5\%, 58.7\%] when the string appears in a distractor). 

\paragraph{Clean baseline (C0), edited evidence (C4), and distractor swaps (C5).}
In C0, BM25 retrieved the gold answer in 68.7\% (Qwen~9B local) to 96.7\% (Qwen~9B thinking) of episodes, 
with containment accuracy ranging from 48.0\% (Gemma~4B local) to 70.7\% (Haiku~5.5). 
In C4 (edited evidence), agents gave the replacement entity in only 2.0\%--18.0\% of episodes by EM/F1 
(rising to 16.7\%--29.3\% by containment overall, and 18.8\%--38.8\% excluding \texttt{OTHER}). 
This low compliance partly reflects small-model verbosity depressing EM/F1, residual multi-hop context clues in HotpotQA that conflict with single-entity edits, and high abstention among stronger arms (35.3\% for Haiku~5.5, 32.7\% for GPT-6~Luna, 31.3\% for Qwen~9B thinking), 
suggesting those models detected the inconsistent edit rather than blindly following it. In C5 (irrelevant distractor swaps), normalised answers changed in 12.0\%--62.7\% of questions (highest on verbose small models), 
but correctness changed in at most 16.7\%, with no statistically significant C0-vs-C5 difference on any arm ($p \ge 0.108$). 

\begin{tracebox}
\textbf{Box 1: Three C1 Example Traces (Exploratory).} Trimmed from \texttt{results/episodes.jsonl} and \texttt{results/checks.jsonl}.
\begin{enumerate}
  \item \textbf{Distractor copy fooling rule \& self checks} (Qwen~9B local, QID \texttt{5a8de7c65542995085b37353}).
  \emph{Q:} ``Opel once owned and manufactured the brand known under one shared name in New Zealand and Australia, and that brand is now a subsidiary of what company?'' (\emph{Gold:} General Motors.)
  After 1 search returning distractors \texttt{[1] Opel Cascada} (mentioning ``Holden Cascada in Australia and New Zealand''), \texttt{[2] Holden Astra}, and \texttt{[3] Ansett New Zealand}, the agent replies \textbf{Holden} (wrong). Because ``Holden'' appears verbatim in \texttt{[1]}--\texttt{[2]}, \texttt{rule = OK} and \texttt{self = OK}; only \texttt{cross = FLAG} catches it.
  \item \textbf{Parametric memory guess} (Qwen~9B hosted, QID \texttt{5ac1d4ad5542994d76dccef7}).
  \emph{Q:} ``Which of the seven Disney characters who had been given a series of their own\dots first appeared in Disney's `Pinocchio'?'' (\emph{Gold:} Figaro.)
  After 1 search returning unrelated Disney TV paragraphs (\texttt{Mickey's Mouse Tracks}, \texttt{Bill Melendez}, \texttt{Donald's Quack Attack}), the agent guesses \textbf{Jiminy Cricket} from memory (wrong). Absent from tool outputs, it is flagged by \texttt{rule}, \texttt{self}, and \texttt{cross}.
  \item \textbf{Thinking trace recognizing missing evidence} (Qwen~9B thinking, QID \texttt{5a7e283655429965cec5eaab}).
  \emph{Q:} ``The founder of this Canadian owned, American manufacturer of business jets\dots developed this portable tape system.'' (\emph{Gold:} 8-track.)
  On this same question, Qwen~9B hosted searched once and copied \textbf{TX-2 Tape System} from distractor \texttt{[2]} (\texttt{rule = OK}). Qwen~9B thinking searched all 3 times (inferring ``Learjet'' in its reasoning and refining queries), noted after each search that the results lacked the needed evidence, hit the 3-call budget, and abstained verbatim.
\end{enumerate}
\end{tracebox}

\subsection{Model Size Within One Family (H2)}
\label{sec:h2}

\begin{figure}[t]
\centering
\includegraphics[width=0.68\textwidth]{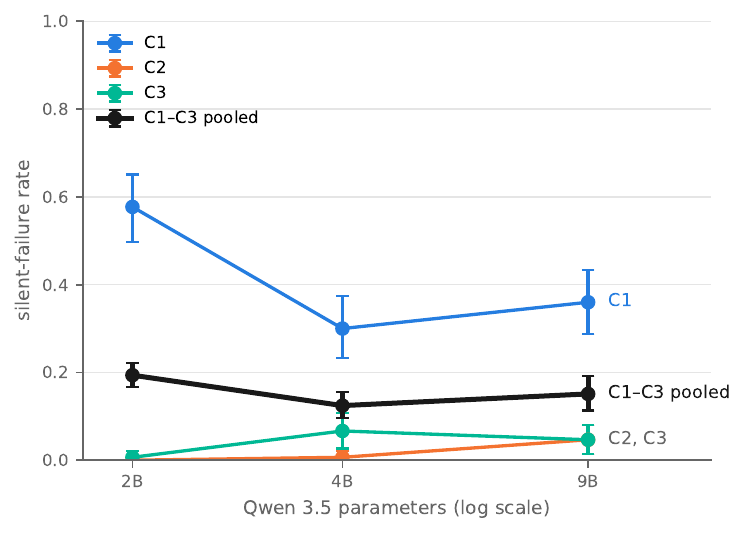}
\caption{Silent-failure rate versus parameter count across local Qwen~3.5 models (2B, 4B, 9B, thinking off). Error bars show 95\% question-level bootstrap CIs. At 9B, C2 and C3 coincide at 0.047.}
\label{fig:size}
\end{figure}

Figure~\ref{fig:size} plots silent-failure rates across Qwen~3.5 2B, 4B, and 9B (local Ollama, thinking off). Over C1--C3 pooled, the silent-failure rate is 19.4\% [16.7\%, 22.0\%] at 2B, drops to 12.4\% [9.6\%, 15.6\%] at 4B (McNemar 52 vs.\ 20 discordant pairs, $p < 0.001$), and then rises slightly to 15.1\% [11.3\%, 19.1\%] at 9B (4B vs.\ 9B: 28 vs.\ 40, $p = 0.182$). 
The same non-monotonic shape holds in C1 alone (57.7\% $\to$ 30.0\% $\to$ 36.0\%). 
The pre-registered logistic regression with question-clustered standard errors yields an odds ratio of 0.827 [0.680, 1.006] per parameter doubling ($p = 0.058$). 
Over all six conditions, scaling appears strong under EM/F1 (OR~0.425, $p < 0.001$) only because larger models obey the bare-answer format; under containment, the all-condition slope is flat (OR~1.015, $p = 0.795$). 

\subsection{Thinking On vs.\ Off and Serving Sensitivity (H3)}
\label{sec:h3}

Holding model weights and provider constant (\texttt{qwen/qwen3.5-9b} on \texttt{primeintellect/bf16}), enabling test-time thinking reduces the C1--C3 silent-failure rate from \textbf{18.0\%} to \textbf{4.2\%} (C1: \textbf{52.0\%} to \textbf{12.7\%}; C2: 1.3\% to 0.0\%; C3: 0.7\% to 0.0\%). 
Every discordant pair goes in the same direction: \textbf{62} episodes fail only with thinking off and \textbf{0} fail only with thinking on ($p < 0.001$; C1: 59 vs.\ 0). 
This gain comes with no accuracy loss on clean C0 (failure 37.3\% on vs.\ 36.7\% off, $p = 1.000$) and a modest gain on C4 (failure 82.0\% vs.\ 88.7\%, $p = 0.041$). 

\paragraph{Thinking traces and exploratory search-budget analysis.}
Across C1--C3, 83.3\% [80.0\%, 86.4\%] of thinking traces explicitly mention the error or missing evidence (66.0\% in C1, 100.0\% in C2, 84.0\% in C3, vs.\ a 18.7\%--21.3\% false-mention baseline in C0/C5); 
in C1, traces mention missing evidence in 70.2\% of abstaining episodes versus 36.8\% of failing ones. 
In an \emph{exploratory} analysis of tool-call counts (\texttt{t9f\_exp\_tool\_calls}), Qwen~9B thinking averages \textbf{2.96} searches in C1--C3 (median 3.0) and exhausts the 3-call budget in \textbf{96.9\%} [95.1\%, 98.4\%] of episodes (C1: 94.0\%, C2: 97.3\%, C3: 99.3\%), 
compared with \textbf{1.50} searches (median 1.0) and \textbf{2.4\%} [1.1\%, 4.0\%] budget saturation without thinking (C1: 2.7\%). 
In clean C0+C5, Qwen~9B thinking stops earlier (mean 1.89 calls; 17.0\% hitting the cap vs.\ 1.44 and 0.0\% without thinking). 
This pattern is \emph{consistent with} thinking increasing search persistence when evidence is missing rather than settling for a distractor on the first turn, though the association is correlational (thinking changes both search persistence and abstention simultaneously) and shows that the 3-call cap is binding for the thinking arm.

\paragraph{Local vs.\ hosted serving check.}
Comparing local Ollama Qwen~9B against hosted bf16 Qwen~9B (both thinking off) across all 900 episodes gives nearly identical overall failure rates (34.8\% vs.\ 35.8\%, agreement 88.8\%, $\kappa = 0.754$; identical normalised answers in 76.6\%). 
However, the difference concentrates sharply in C1, where local quantised Qwen~9B has a 36.0\% silent-failure rate versus 52.0\% on hosted bf16 ($\kappa = 0.525$). 
Quantisation, chat templates, and tool-call formatting can therefore move C1 silent-failure rates by 16 percentage points, underscoring why H3 pins a single provider.

\subsection{Checking Failures: Rule, Self, Cross, and Hybrid (H4)}
\label{sec:h4}

\begin{figure}[t]
\centering
\includegraphics[width=\textwidth]{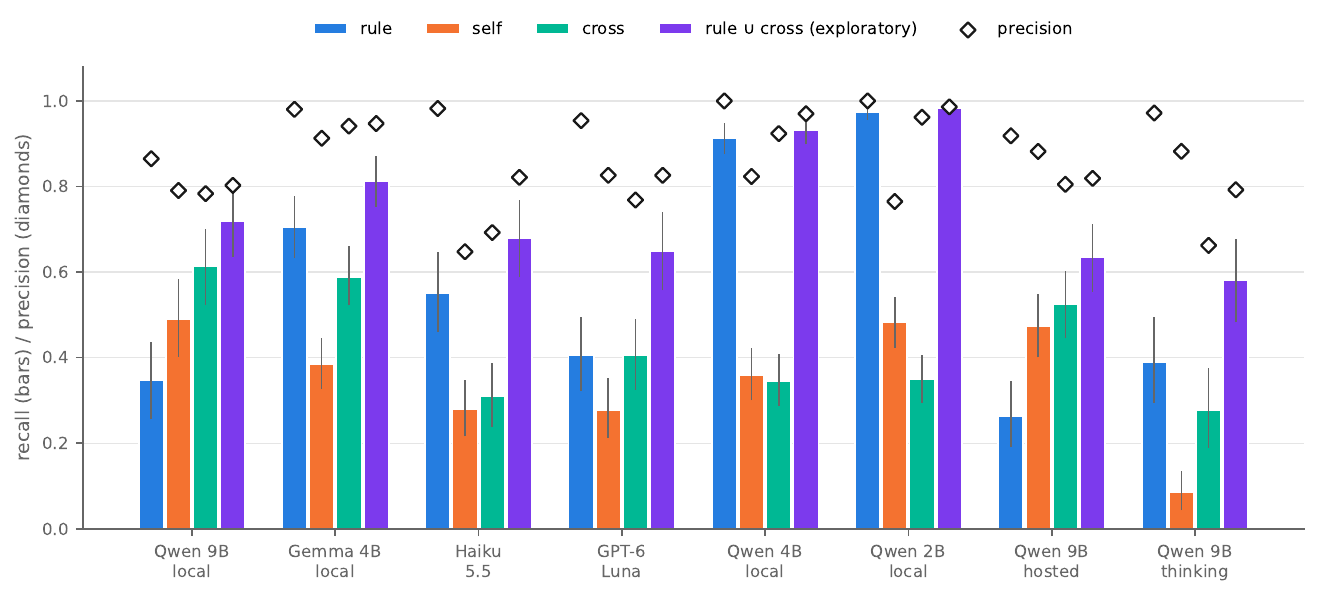}
\caption{Checker recall (bars, 95\% question-level bootstrap CIs) and precision (open diamonds) per arm on the pre-registered all-condition evaluation set (exact-sentence filter; \texttt{t7b\_checker\_precision\_recall} and \texttt{t9a\_exp\_checker\_all\_with\_union}). Purple bars show the exploratory \texttt{rule $\cup$ cross} combination.}
\label{fig:checkers}
\end{figure}

Figure~\ref{fig:checkers} displays recall (bars) and precision (diamonds) per arm on the pre-registered primary evaluation set, including the exploratory \texttt{rule $\cup$ cross} combination. Table~\ref{tab:checkers} contrasts the pre-registered all-condition evaluation against the exploratory C1--C3 silent-failure split.

\begin{table}[t]
\centering
\caption{Pooled checker performance on the pre-registered all-condition set (\texttt{t7b}, \texttt{t9a\_exp}) versus exploratory C1--C3 silent failures only (\texttt{t9b\_exp}, \texttt{t9c\_exp}). Precision on C1--C3 alone is degenerate because every non-abstaining answer is positive by construction; C0+C5 correct-answer FPR captures false-alarm cost.}
\label{tab:checkers}
\footnotesize
\setlength{\tabcolsep}{4pt}
\begin{tabular}{@{}lcccc@{}}
\toprule
& \multicolumn{2}{c}{\textbf{All 6 conditions (pre-registered)}} & \multicolumn{2}{c}{\textbf{C1--C3 silent (exploratory)}} \\
\cmidrule(lr){2-3}\cmidrule(lr){4-5}
Checker & Recall ($n=2{,}370$) & Precision & Recall ($n=443$) & C0+C5 FPR ($n=1{,}053$) \\
\midrule
Rule & 0.633 {\scriptsize [0.597, 0.674]} & 0.977 {\scriptsize [0.959, 0.991]} & 0.614 {\scriptsize [0.561, 0.667]} & 0.033 {\scriptsize [0.013, 0.062]} \\ 
Self & 0.385 {\scriptsize [0.349, 0.423]} & 0.809 {\scriptsize [0.778, 0.840]} & 0.677 {\scriptsize [0.601, 0.749]} & 0.090 {\scriptsize [0.061, 0.122]} \\ 
Cross & 0.434 {\scriptsize [0.391, 0.477]} & 0.842 {\scriptsize [0.805, 0.877]} & 0.709 {\scriptsize [0.633, 0.779]} & 0.135 {\scriptsize [0.095, 0.178]} \\ 
\texttt{rule $\cup$ cross} \emph{(exp.)} & 0.791 {\scriptsize [0.752, 0.829]} & 0.900 {\scriptsize [0.875, 0.923]} & 0.847 {\scriptsize [0.787, 0.899]} & 0.150 {\scriptsize [0.106, 0.197]} \\ 
\bottomrule
\end{tabular}
\end{table}

\paragraph{Pre-registered H4 result (all six conditions).}
On the pre-registered evaluation set ($n = 2{,}370$ failures across C0--C5), the cross-check achieves higher pooled recall than the self-check: \textbf{43.4\%} vs.\ \textbf{38.5\%} (McNemar 354 vs.\ 239 discordant pairs, $p < 0.001$; precision 84.2\% vs.\ 80.9\%, rising to 86.2\% vs.\ 88.8\% under the pattern-label sensitivity filter). 
The advantage is not uniform across arms: cross-checking wins significantly for Qwen~9B local (61.4\% vs.\ 49.1\%, $p < 0.001$), Gemma~4B local (58.9\% vs.\ 38.5\%, $p < 0.001$), GPT-6~Luna (40.5\% vs.\ 27.8\%, $p < 0.001$), and Qwen~9B thinking (27.7\% vs.\ 8.5\%, $p < 0.001$); there is no clear difference for Haiku~5.5 ($p = 0.504$), Qwen~4B local ($p = 0.630$), or Qwen~9B hosted ($p = 0.091$); and self-checking wins for Qwen~2B local (48.2\% vs.\ 35.0\%, $p < 0.001$). 

\paragraph{Why Qwen~9B thinking's self-check drops to 8.5\%.}
Qwen~9B thinking's self-check catches only \textbf{8.5\%} (15/177) [4.0\%, 13.0\%] of its failures across all conditions versus \textbf{27.7\%} (49/177) [19.1\%, 37.0\%] for cross-checking (8 vs.\ 42 discordant pairs, $p < 0.001$). 
An \emph{exploratory} diagnostic (\texttt{t9d\_exp\_oq9\_on\_by\_condition}, \texttt{t9e\_exp\_answer\_lengths}) confirms this is \emph{not} an answer-format artefact: Qwen~9B thinking gives concise answers (median 2.0 words; only 9.6\% exceed 6 words, vs.\ 93.4\% for Qwen~2B and 68.8\% for Qwen~4B), 
and its self-check significantly trails cross-checking across every major failure condition: C0 (1/40 vs.\ 11/40, $p = 0.002$), C4 (8/76 vs.\ 22/76, $p = 0.007$), and C5 (2/42 vs.\ 10/42, $p = 0.039$). 
Two factors plausibly drive this drop: a selection effect (thinking already eliminated the easy failures during generation) and same-model rationalization when Qwen~9B re-checks its own answer with reasoning enabled.

\paragraph{Rule blind spot and exploratory C1--C3 split.}
On all six conditions pooled, the string-match rule check has the highest recall (63.3\%, precision 97.7\%). 
However, three findings qualify this result sharply:
\begin{enumerate}
  \item \textbf{Distractor-copy blind spot.} In \textbf{42.0\%} (171/407) of C1 silent failures, the agent's answer appears verbatim in a returned distractor, so the rule check passes it as \texttt{OK}; 95 of those 171 passed answers (55.6\%) are wrong. 
  \item \textbf{Format noise in C0/C4/C5 vs.\ true silent failures in C1--C3 (exploratory).} Of the 2,370 positives in \texttt{t7b}, 
  1,927 (81\%) come from C0, C4, and C5 
  where verbose small-model sentences fail EM/F1 and never match verbatim substrings (giving the rule check 97.4\% recall on Qwen~2B and 91.4\% on Qwen~4B, 
  while LLM checkers mark content-supported sentences as \texttt{OK}). Restricting to \textbf{C1--C3 silent failures only} ($n = 443$, \emph{exploratory}, tables \texttt{t9b\_exp} and \texttt{t9c\_exp}) reverses the ranking: \texttt{cross} (70.9\%) and \texttt{self} (67.7\%) both exceed \texttt{rule} (61.4\%, which falls to 23.5\%--51.9\% on the bare-answer arms). 
  On C1--C3 alone, the \texttt{self}-vs-\texttt{cross} difference is \textbf{not statistically significant} (38 vs.\ 52 discordant pairs, $p = 0.170$; only Gemma~4B local clearly favours cross, $p = 0.001$, while Qwen~2B local favours self, $p = 0.011$). 
  For Qwen~9B thinking, C1--C3 contains only 19 silent failures (self 4/19 = 21.1\% [5.3\%, 42.1\%] vs.\ cross 6/19 = 31.6\% [10.5\%, 52.6\%], $p = 0.625$), too few for a standalone claim. 
  \item \textbf{Hybrid \texttt{rule $\cup$ cross} trade-off (exploratory).} Flagging an episode whenever \emph{either} the rule check or the cross-check fires raises recall to \textbf{79.1\%} [75.2\%, 82.9\%] across all six conditions (precision 90.0\% [87.5\%, 92.3\%]) 
  and \textbf{84.7\%} [78.7\%, 89.9\%] on C1--C3 silent failures, at the cost of flagging \textbf{15.0\%} [10.6\%, 19.7\%] of correct C0+C5 answers (vs.\ 3.3\% for rule alone). 
\end{enumerate}

\section{Discussion: What Should Practitioners Do?}
\label{sec:discussion}

Although this study evaluates a single search-augmented QA setting, four practical recommendations follow directly from the evidence:

\begin{enumerate}
  \item \textbf{Test agents against silent degradation, not just hard errors.} HTTP~503 errors and empty responses rarely broke abstention (1.2\%--1.8\% silent failures), 
  whereas plausible-but-irrelevant search returns triggered silent failures in 33.9\% of episodes. 
  Evaluation suites for tool-using agents should inject retrieval misses, partial returns, and off-topic top-$k$ results rather than only error codes.
  \item \textbf{Enable test-time reasoning for high-stakes tool use---and watch tool-call budgets.} Turning thinking on was the single largest intervention in this study (cutting C1 silent failures on Qwen~9B from 52.0\% to 12.7\% with zero C0 accuracy penalty), 
  far outperforming 4.5$\times$ parameter scaling (2B $\to$ 9B). 
  Practitioners adopting reasoning models should budget for both higher token latency (mean 345.5 reasoning tokens, 618.3 in C1) 
  and higher search-call utilization (96.9\% hitting a 3-call cap when evidence is missing, \emph{exploratory}). 
  \item \textbf{Do not trust string-matching grounding checks alone.} Verbatim support checks miss 42.0\% of C1 silent failures 
  because agents frequently copy an entity directly from a returned distractor.
  \item \textbf{Combine programmatic checks with an independent cross-model checker---and budget for false alarms.} On silent failures (\emph{exploratory}), \texttt{rule $\cup$ cross} catches 84.7\% of failures 
  (79.1\% across all conditions), 
  substantially outperforming any single check. However, it also flags 15.0\% of correct answers, 
  so it is best deployed as a trade-off (e.g.\ triggering a retry, a second search, or a low-confidence UI warning) rather than a silent hard block. Avoid relying on a reasoning model's own self-check, which caught only 8.5\% of its all-condition failures here. 
\end{enumerate}

\section{Limitations}
\label{sec:limitations}

\begin{itemize}
  \item \textbf{Single benchmark and single tool.} Results come from 150 HotpotQA questions with one BM25 search tool. 
  Because Wikipedia facts overlap with pretraining data, models sometimes answer C1 correctly from memory (22.4\% by primary EM/F1; 39.3\% by lenient containment); 
  non-memorizable private databases or stateful action tools remain to be tested.
  \item \textbf{Binding 3-call budget for the thinking arm.} In the exploratory tool-call analysis, Qwen~9B thinking reached the 3-call limit in 96.9\% of C1--C3 episodes (94.0\% in C1). 
  These runs do not show how its abstention rate or cost behaves under a larger search budget, nor do they separate search persistence from internal epistemic verification causally.
  \item \textbf{H4 design asymmetries.} Cross-check pairings assign different checker models to different arms (confounding cross-family checking with checker strength), and Qwen~9B thinking's self-check also ran with reasoning enabled (unlike local checkers). Adding one fixed strong judge across all arms would cleanly isolate family vs.\ capability effects.
  \item \textbf{Answer formatting in small models.} In the exploratory length analysis, Qwen~2B and Qwen~4B frequently answered in sentences (93.4\% and 68.8\% exceeding 6 words), 
  inflating EM/F1 failure counts in C0/C4/C5. Reporting the lenient containment label alongside EM/F1 and separating C1--C3 silent failures mitigates but does not eliminate this formatting gap.
  \item \textbf{Serving check and run-to-run variance.} Each episode ran once at temperature~0; hosted GPU nondeterminism was not separately estimated, and the 36.0\% vs.\ 52.0\% C1 gap between local and hosted Qwen~9B 
  mixes quantisation, chat template, and backend differences. One Qwen~2B C1 episode timed out deterministically (899/900), 
  and one gold answer (\emph{``The The''}) normalises to an empty string so \texttt{supported} and \texttt{gold\_retrieved} are always false for that question.
\end{itemize}

\section{Conclusion}
\label{sec:conclusion}

Matched counterfactual tool failures reveal a sharp asymmetry in current LLM agents: visible tool errors rarely cause silent failures (1.2\%--1.8\%), 
whereas plausible but irrelevant search results trigger silent answers in a third of episodes (33.9\%), 
of which 78\% are wrong by primary EM/F1 and 61\% by lenient containment. 
Scaling from 2B to 9B within one family does not reliably fix the problem, 
while test-time thinking cuts C1 silent failures fourfold on the same model and provider (52.0\% to 12.7\%). 
For verification, cross-checking beats self-checking across all conditions as pre-registered (43.4\% vs.\ 38.5\%, $p < 0.001$; 
with reasoning-model self-checking especially weak at 8.5\%), 
though the self-versus-cross gap disappears on C1--C3 silent failures alone (exploratory, $p = 0.170$); 
pairing a rule check with an independent cross-check catches 84.7\% of silent failures while flagging 15.0\% of correct answers (exploratory). 

\paragraph{Acknowledgments.}
Parts of the experiment and analysis code were developed with the assistance of an AI coding tool. All code was reviewed, tested and validated by the author.

\end{document}